\pdfoutput=1
\documentclass[journal,twoside,web]{ieeecolor}
\usepackage{jsen}
\usepackage[T1]{fontenc}
\usepackage{cite}
\usepackage{amsmath,amssymb,amsfonts}
\usepackage{graphicx}
\usepackage[export]{adjustbox}
\usepackage{textcomp}
\usepackage{wrapfig}
\usepackage{booktabs}
\usepackage{multirow}
\usepackage[hidelinks]{hyperref}

\definecolor{abstractbg}{rgb}{0.89804,0.94510,0.83137}
\makeatletter
\def\fnum@table{{\color{subsectioncolor}\sf TABLE~\thetable}}
\def\fnum@figure{{\color{subsectioncolor}\sf Fig.~\thefigure}}
\makeatother
\let\jsenoriginalincludegraphics\includegraphics
\renewcommand{\includegraphics}[2][]{\begingroup\edef\jsenimage{#2}\def\jsenlogo{LOGO-jsen-web.eps}%
 \ifx\jsenimage\jsenlogo\jsenoriginalincludegraphics[#1]{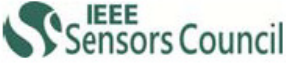}%
 \else\jsenoriginalincludegraphics[#1]{#2}\fi\endgroup}
\usepackage{eso-pic}
\AddToShipoutPictureFG*{\AtPageUpperLeft{\put(\LenToUnit{0.5\paperwidth},\LenToUnit{-15pt}){\makebox[0pt]{\scriptsize\normalfont This work has been submitted to the IEEE for possible publication. Copyright may be transferred without notice, after which this version may no longer be accessible.}}}}
\begin{document}
\bstctlcite{IEEEcontrol}
\title{Omnidirectional Terrain Classification for Single-Camera Mobile Robots Using Panoramas From a LiDAR-Conditioned Diffusion Model}
\author{HyunSeo Jang, MinHyoung Jeoung, and YoungEun Song
\thanks{\hyphenpenalty=10000\exhyphenpenalty=10000 This work was supported by the Korea government (MSIT) through the COMPA under Grant RS-2025-02315174-2027, and by MOTIE, Korea, through the Technology Innovation Program under Grant RS-2024-00433599. This article is based on the M.S. thesis of HyunSeo Jang~\cite{jang2026thesis}. HyunSeo Jang and MinHyoung Jeoung contributed equally to this work. (Corresponding author: YoungEun Song.)}
\thanks{\hyphenpenalty=10000\exhyphenpenalty=10000 HyunSeo Jang, MinHyoung Jeoung, and YoungEun Song are with the Department of Mobility Science and Engineering, Korea University, Sejong 30019, Republic of Korea (e-mail: kelvin926@korea.ac.kr, mhj604@korea.ac.kr, tdsong@korea.ac.kr).}}

\IEEEtitleabstractindextext{%
\setlength{\fboxsep}{5pt}\fcolorbox{abstractbg}{abstractbg}{%
\begin{minipage}{\dimexpr\textwidth-10pt\relax}%
\setlength{\intextsep}{1pt}\begin{wrapfigure}[15]{r}{3in}%
\includegraphics[width=3in]{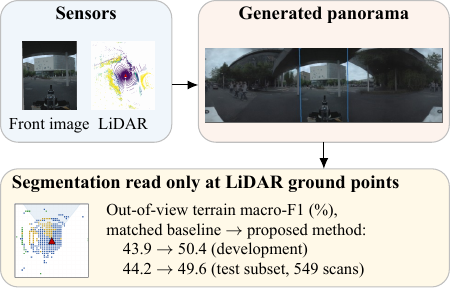}%
\end{wrapfigure}%
\begin{abstract}
Terrain-aware mobile robots need the ground class on all sides, yet many carry only one front camera and a 360$^\circ$ light detection and ranging (LiDAR) sensor, so ground color and texture are observed only ahead. We infer the missing appearance and use it only where the LiDAR sensor measures the ground. A diffusion model conditioned on the current front image and LiDAR scan generates a 360$^\circ$ panorama that keeps the measured front pixels. A frozen segmentation model segments the panorama, and its class probabilities are sampled only at LiDAR ground points and pooled into 1-m cells, so the generated image adds no spatial measurements. A gradient-boosting classifier fuses these features with LiDAR geometry, bird's-eye-view features, and front-view semantics. We evaluated the method on one ShanghaiTech Mapping Robot traversal, in which 64.5\% of the labeled ground cells lie outside the front-camera view. Over a matched baseline without generated features, out-of-view F1 against automatic labels on a test subset rose from 57.8 to 67.7 for sidewalk and from 51.4 to 63.6 for road, and macro-F1 rose from 44.2 to 49.6. A population-weighted human-judgment estimate of out-of-view accuracy rose from 67.3\% to 76.2\%.
\end{abstract}

\end{minipage}}}

\maketitle

\section{Introduction}
\label{sec:introduction}
\IEEEPARstart{M}{obile} robots now operate on sidewalks among pedestrians, and they must judge on every side whether the ground lies in their operating zone and how much traction it offers. A sidewalk robot must avoid entering the road when it turns or reverses, and reported dry-surface friction coefficients of grass and dirt are about half those of concrete or asphalt~\cite{noon1994engineering,cenek2005grass}, which changes the safe speed and stopping distance. Stair-climbing robots with compliant pedal wheels~\cite{jang2026cebo} and wheel-legged robots that use arm motion for launch acceleration~\cite{jang2026kalo} likewise depend on the traction of the surface they move onto.

Many robots that operate among pedestrians carry one front camera and a rotating light detection and ranging (LiDAR) sensor. The LiDAR sensor measures range and intensity in every direction, but the camera covers a narrow sector: on the platform studied here, the front image spans about 72$^\circ$ of the panorama azimuth~\cite{jang2026thesis}, and 64.5\% of the labeled ground cells between 1 and 30~m lie outside the front-camera view. LiDAR intensity has been used to estimate road adhesion~\cite{li2024adhesion}, but its values depend on surface properties, measurement geometry, and sensor processing~\cite{cheng2022intensity}. Radar surface sensors classify the ground directly ahead of the vehicle~\cite{jang2026radar}, and wide-angle or additional cameras~\cite{ge2026ssmdetr} extend coverage at a cost in hardware and calibration.

Camera--LiDAR fusion supplies appearance only within the camera views. PointPainting attaches image segmentation scores to LiDAR points~\cite{vora2020pointpainting}, and BEVFusion merges camera and LiDAR features in a bird's-eye-view (BEV) grid~\cite{liu2023bevfusion}. Distillation methods such as LiDAR2Map and ScaLR transfer image knowledge into LiDAR features during training~\cite{wang2023lidar2map,puy2024scalr}, yet at run time they receive no new appearance observations. Diffusion models can now complete a 360$^\circ$ panorama from a partial view~\cite{rombach2022ldm,wu2024panodiffusion}, but a generated image is an estimate rather than an observation, and using it as a camera would add hallucinated objects or boundaries to the map.

This work therefore uses the generated panorama only to estimate which terrain class the ground resembles at locations that the LiDAR sensor has measured. A LiDAR-conditioned diffusion model first completes a 360$^\circ$ panorama around the measured front image. A frozen segmentation model then segments the panorama at image resolution, so that texture differences such as paving blocks versus asphalt are not averaged over coarse BEV grid cells. The class probabilities are sampled only at the pixels onto which current LiDAR ground points project, so every cell position comes from the LiDAR scan. Finally, a classifier fuses these generated features with the sensor features and learns how much to rely on them (Fig.~\ref{fig:overview}). The contributions are as follows.
\begin{enumerate}
\item A LiDAR-conditioned diffusion generator that completes a 360$^\circ$ panorama from one front camera and the current LiDAR scan while keeping the measured front pixels.
\item A LiDAR-grounded readout that segments the generated panorama at image resolution and samples its class probabilities only at LiDAR ground points, so that generated content supplies class evidence but no spatial measurements.
\item A matched evaluation, with ablation and robustness checks, in which the generated features raise out-of-view macro-F1 by 4.2 to 6.5 points, mainly through sidewalk and road, and raise a population-weighted human-judgment estimate of out-of-view accuracy from 67.3\% to 76.2\%.
\end{enumerate}

\section{Related Work}
\label{sec:related}
\subsection{Camera--LiDAR Fusion and Terrain Sensing}
Point-level fusion projects image semantics onto LiDAR points~\cite{vora2020pointpainting}, and feature-level fusion combines image and LiDAR features in a shared BEV space~\cite{liu2023bevfusion}. Cong \textit{et al.} compensate camera BEV features with LiDAR where cameras with different fields of view truncate the scene~\cite{cong2025bev}. These methods obtain direct image evidence only from the available cameras. For terrain, GA-Nav segments terrain from the forward image~\cite{guan2022ganav}, and Vachmanus \textit{et al.} fuse red-green-blue (RGB) and thermal images to segment snowy roads and sidewalks~\cite{vachmanus2021snow}. LiDAR-inertial cost maps~\cite{wang2024traversability} and LiDAR--vision--language fusion~\cite{li2026lvl} address off-road traversability and freespace. UFO estimates dense off-road terrain maps from an RGB image and a single LiDAR sweep with uncertainty-aware pseudo-labels~\cite{kim2024ufo}. Amodal layout estimation~\cite{mani2020monolayout} and semantic scene completion~\cite{behley2019semantickitti} predict semantics in unobserved regions directly in BEV or voxels, without an intermediate image. This work addresses appearance-based terrain classification beside and behind a robot with one camera.

\subsection{Generative Completion of Sensor Data}
Latent diffusion models denoise in a compressed latent space~\cite{rombach2022ldm}, and spatial conditions can steer them through adapters or copied encoders~\cite{mou2023t2iadapter,zhang2023controlnet}. PanoDiffusion completes 360$^\circ$ panoramas from partial views~\cite{wu2024panodiffusion}, and LidarPainter uses LiDAR-conditioned diffusion for novel-view reconstruction~\cite{ji2026lidarpainter}. In sensing, DMPG-BEV generates point-cloud features from cameras to avoid a LiDAR sensor~\cite{liu2025dmpgbev}, and a diffusion model has removed occluding pedestrians from monocular images for visual localization~\cite{yang2023deocclusion}. Percep360 uses synthesized panoramas to augment BEV-segmentation training~\cite{teng2026percep360}, and MagicDrive generates multi-camera street views from 3-D geometry controls~\cite{gao2024magicdrive}. Here the generated panorama is a run-time input that supplies terrain-class evidence outside the front-camera view, and it is evaluated by classification at LiDAR ground points rather than by image fidelity.

\section{Sensing Configuration and Method}
\label{sec:method}
\subsection{Sensing Configuration and Problem Definition}
\begin{figure*}[!t]
\centering
\includegraphics{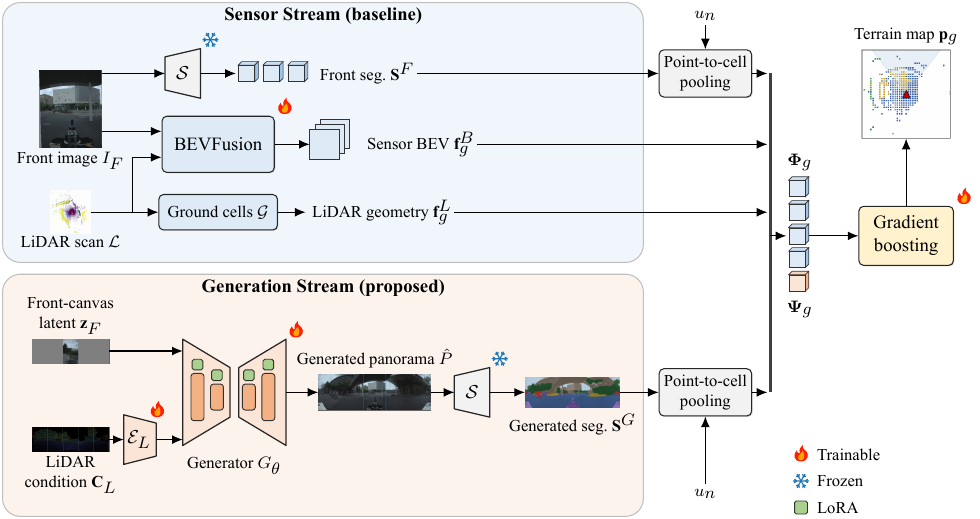}
\caption{Data flow at inference. Flames mark modules trained here, snowflakes pretrained modules used unchanged, and green squares LoRA weights. The sensor stream (top) gives the baseline features $\boldsymbol\Phi_g$, and the generation stream (bottom) adds $\boldsymbol\Psi_g$ from the segmentation $\mathbf S^G$ of the generated panorama, sampled at pixels $u_n$ of LiDAR points. $\mathcal E_L$ is the sensor encoder and $\mathcal S$ the segmentation model. Section~\ref{sec:method} defines the others.}
\label{fig:overview}
\end{figure*}

At time $t$, the robot provides one front RGB image $I_F$, one LiDAR scan $\mathcal L$, and the calibration $\mathcal C$ between the LiDAR sensor and the camera rig (Table~\ref{tab:sensors}). The scan is rotated to the image timestamp with the gyroscope of the inertial measurement unit (IMU), and scans whose median return time is more than 85~ms from the image are skipped. Past frames and accumulated point clouds are not used. Points are expressed in a robot frame ($x$ forward, $y$ left, $z$ up). A ground plane is fitted to the current scan by random sample consensus (RANSAC) over flat 1-m columns. Points within $\pm0.12$~m of the plane are ground points (Supplementary Section~S1-A), and points closer than 1~m (the robot body) or farther than 30~m are discarded. Ground points are binned into 1-m cells $g\in\mathcal G$. A cell is \textit{out of view} when none of its points retains a front-camera correspondence after projection and nearest-point filtering. The output is a probability vector $\mathbf p_g$ over sidewalk, road, grass, and dirt for each out-of-view cell (Fig.~\ref{fig:overview}).

\begin{table}[!t]
\centering
\caption{Sensor Specifications of the Data-Collection Platform}
\label{tab:sensors}
\setlength{\tabcolsep}{3.5pt}
\renewcommand{\arraystretch}{1.15}
\begin{tabular}{@{}llll@{}}
\toprule
Sensor & Model & Specification & Role \\
\midrule
Front camera & FLIR Ladybug5+ & About 72$^\circ$ & Input $I_F$ \\
Other cameras & FLIR Ladybug5+ & 4 horizontal & \begin{tabular}[t]{@{}l@{}}Training and\\ evaluation\end{tabular} \\
LiDAR & Hesai PandarQT & \begin{tabular}[t]{@{}l@{}}64 beams, 10~Hz\\ 360$^\circ\times$104.2$^\circ$\end{tabular} & Input $\mathcal L$ \\
IMU & Xsens MTi-630R & Gyroscope & Scan deskewing \\
\bottomrule
\end{tabular}
\end{table}

The four other horizontal cameras are used only for training and evaluation. At run time, their calibration defines only the canvas geometry, so a robot without them can use the same layout as a virtual rig fixed to its LiDAR frame. The panorama has $H\times W=320\times1024$ pixels, and each pixel $u$ stores its source camera, the camera origin $\mathbf o(u)$, and the unit ray $\mathbf d(u)$, with the front at the center and the rear at both ends. The front image is resampled into the pixels whose source camera is the front camera, giving a front canvas $P_F$ and a mask $O_F$ that is 1 where measured pixels exist. LiDAR points are projected with each pixel's source-camera geometry, keeping the nearest point per pixel, and the LiDAR condition stores per pixel the log range, a valid-return mask, the log point count, intensity, point coordinates, ray direction, and camera origin, which gives $\mathbf C_L\in\mathbb R^{13\times H\times W}$.

\subsection{LiDAR-Conditioned Panorama Generation}
The generator $G_\theta$ extends the Stable Diffusion 1.5 inpainting model~\cite{rombach2022ldm} without text conditioning. The noisy latent, the inpainting mask, and the front-canvas latent $\mathbf z_F$ encoded from $P_F$ form a $9\times40\times128$ input. A convolutional sensor encoder $\mathcal E_L$ maps $\mathbf C_L$ to multi-scale features $\mathbf F_L$. Because LiDAR data contain no color, these features query the front image through cross-attention restricted to observed regions (Supplementary Section~S1-B),
\begin{equation}
\mathbf F_{\mathrm{ref}}=\operatorname{Attn}_{O_F}\big(Q(\mathbf F_L),\,K(\mathbf z_F,\mathbf d,\mathbf o),\,V(\mathbf z_F,\mathbf d,\mathbf o)\big),
\label{eq:frontref}
\end{equation}
where $Q$, $K$, and $V$ are the query, key, and value projections. The result is added to the U-Net features in the manner of T2I-Adapter and ControlNet~\cite{mou2023t2iadapter,zhang2023controlnet}. A local multi-scale attention lets each latent position attend to 16 fine and 9 coarse LiDAR tokens of the same camera, with zero output where no point exists. Sampling uses 20 (or 8) denoising diffusion implicit model (DDIM) steps~\cite{song2021ddim} with circular padding across the rear seam, and the measured front pixels are kept:
\begin{equation}
\hat P=O_F\odot P_F+(1-O_F)\odot D(\hat{\mathbf z}_0),
\label{eq:composite}
\end{equation}
where $\odot$ is elementwise multiplication, $D$ the autoencoder decoder, and $\hat{\mathbf z}_0$ the denoised latent. Pixels outside $O_F$ remain estimates.

The generator is trained on five-camera panoramas from the training interval, with errors averaged only where a real camera covers the target. The loss combines five terms: noise prediction, image, semantic agreement (frozen Mask2Former~\cite{cheng2022mask2former}), instance (Segment Anything Model 3, SAM~3~\cite{carion2025sam3}), and LiDAR range, the last computed on an auxiliary range head of the sensor encoder. Training adapts the U-Net with low-rank adaptation (LoRA) weights~\cite{hu2021lora}. A second stage adds the local attention and a frozen vision-language model that reads the generated panorama only during training (Supplementary Section~S1-B).

\subsection{LiDAR-Grounded Semantic Readout}
A frozen Common Objects in Context (COCO) panoptic Mask2Former $\mathcal S$ with a Swin-L backbone~\cite{cheng2022mask2former,lin2014coco} segments the front canvas $P_F$ and the panorama at twice their resolution. The panorama is first padded with 128 wrapped columns on each side so that the rear seam is continuous, and the mask logits are resampled to the canvas resolution. At pixel $u$, the probabilities over $K=133$ classes are obtained from the mask logits $m_q$ and class scores $\boldsymbol\ell_q$ of the $N_q$ queries,
\begin{equation}
s_k(u)\propto\sum_{q=1}^{N_q}\operatorname{softmax}(\boldsymbol\ell_q)_k\,\sigma\big(m_q(u)\big),
\label{eq:m2f}
\end{equation}
where $\sigma$ is the sigmoid function. The query softmax includes the no-object class, whose score is dropped before $s_k(u)$ is normalized over the $K$ classes. The probabilities are grouped into sidewalk (pavement, platform, floor, floor-wood), road (road, railroad), grass (grass, playingfield), dirt (dirt, gravel, sand, snow), and other, giving maps $\mathbf S^F$ and $\mathbf S^G$.

\begin{figure}[!t]
\centering
\includegraphics[width=3.41in]{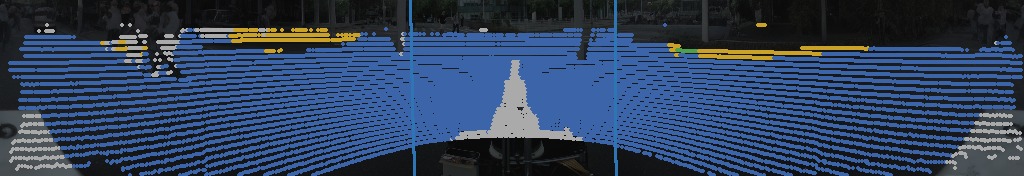}\\[0.3mm]
{\footnotesize (a)}\\[0.8mm]
\includegraphics[width=3.41in]{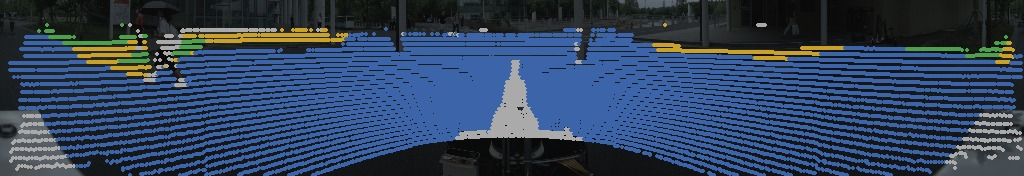}\\[0.3mm]
{\footnotesize (b)}\\[0.8mm]
\begin{minipage}[t]{0.48\columnwidth}\centering\includegraphics{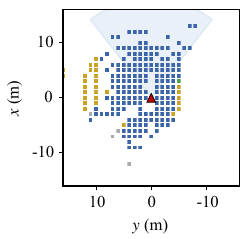}\\{\footnotesize (c)}\end{minipage}\hfill
\begin{minipage}[t]{0.48\columnwidth}\centering\includegraphics{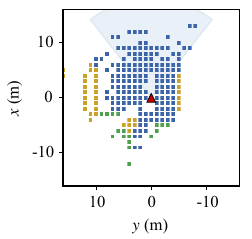}\\{\footnotesize (d)}\end{minipage}\\[0.8mm]
\includegraphics{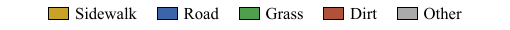}
\caption{Reading a generated panorama at LiDAR ground points (lower 55\% shown). (a) Ground points colored by the segmentation of the generated panorama, with the measured front image between the blue lines. (b) The same points on the segmentation of the five-camera panorama. (c) Majority class per 1-m cell from (a). (d) Automatic cell labels. In (c) and (d), the red triangle is the robot, the shaded sector the front-camera view, $x$ forward and $y$ left, in meters.}
\label{fig:pooling}
\end{figure}

Each point--camera correspondence $n$ maps a LiDAR point to a canvas pixel $u_n$ using $\mathcal L$ and $\mathcal C$ alone, and $v_n=1$ marks the point nearest to the camera origin among those mapped to the same pixel. A point near a camera border can contribute one correspondence per camera, and pooling is over these correspondences. For each cell $g$, point-to-cell pooling over the set $\mathcal N_g^G=\{n\in g: v_n=1,\ O_F(u_n)=0\}$ gives
\begin{equation}
\bar{\mathbf s}_g^G=\frac{1}{|\mathcal N_g^G|}\sum_{n\in\mathcal N_g^G}\mathbf S^G(u_n).
\label{eq:pool}
\end{equation}
For an empty set, the terrain components are zero and the other component is one. Appending the correspondence count $\log(1+|\mathcal N_g^G|)$ gives the six-dimensional feature $\mathbf q_g^G$. The front feature $\mathbf q_g^F$ is computed in the same way from $\mathbf S^F$ with $O_F(u_n)=1$, so its set is empty for out-of-view cells. Because $u_n$ and $v_n$ depend only on the scan and calibration, a different generation seed leaves the correspondences and cells unchanged. Fig.~\ref{fig:pooling} illustrates the readout. In that scan, the generated majority class agreed with the automatic label in 78.1\% of the 146 out-of-view cells.

\subsection{Terrain-Feature Fusion}
Each cell receives sensor features $\boldsymbol\Phi_g=[\mathbf f_g^L,\mathbf f_g^B,\mathbf q_g^F]$ and generated features $\boldsymbol\Psi_g=\mathbf q_g^G$. The 10-dimensional LiDAR geometry feature $\mathbf f_g^L$ summarizes point count, intensity, height, and cell position. The sensor BEV feature $\mathbf f_g^B$ comes from a BEVFusion model~\cite{liu2023bevfusion} that takes only the front camera and the LiDAR scan and was adapted by feature distillation~\cite{wang2023lidar2map,puy2024scalr} (Supplementary Section~S1-C). Regional means and maxima of its 512-dimensional output are sampled at each cell from a fine or a coarse grid, and the 1,024 values are reduced to 32 dimensions by principal component analysis fitted on training data. The proposed classifier uses 54 features and the matched baseline the 48 features of $\boldsymbol\Phi_g$:
\begin{equation}
\mathbf p_g=h_\psi\big(\boldsymbol\Phi_g,\boldsymbol\Psi_g\big),\qquad \mathbf p'_g=h'_{\psi'}\big(\boldsymbol\Phi_g\big).
\label{eq:fusion}
\end{equation}
Both are histogram gradient-boosting classifiers~\cite{pedregosa2011scikit} with 400 iterations. Each is fitted on labeled training cells both inside and outside the front-camera view, so that one tree ensemble covers both regions. Class weights are $w_c=N/(4N_c)$, where $N_c$ of the $N$ training cells belong to class $c$ after each class is capped at 40,000 cells. Hyperparameters are chosen by five-fold cross-validation on training data, with each 180-s block in a single fold. During classifier fitting, the generator, BEVFusion, and the segmentation model remain frozen.

\section{Experimental Setup}
\label{sec:setup}
\subsection{Data and Evaluation Subsets}
The ShanghaiTech Mapping Robot dataset provides synchronized and calibrated LiDAR, camera, and IMU data~\cite{xu2024mappingrobot}. All data come from one campus traversal, split by time: the first 80\% of the drive (about 1.1~km) was used for training and the last 20\% (239~m, about 5~min) for evaluation, separated by a 20-s gap. Table~\ref{tab:data} lists the three evaluation subsets drawn from the evaluation interval: the development subset (243 scans at about 1.2-s spacing), Test~1 (four sequences of 32 scans at 0.2- to 0.33-s spacing), and Test~2 (549 scans at 0.4-s spacing, excluding the scans of the other two subsets). The three subsets are interleaved frames of the same evaluation route. The generator used all 18,369 camera frames of the training interval, and the classifier the 10,351 of 12,225 training scans with terrain labels. Classifier fitting and hyperparameter selection used training data only.

\begin{table}[!t]
\centering
\caption{Evaluation Subsets and Labeled Ground Cells}
\label{tab:data}
\setlength{\tabcolsep}{4pt}
\begin{tabular}{@{}lcccc@{}}
\toprule
 & & \multicolumn{2}{c}{Labeled cells} & \\
\cmidrule(lr){3-4}
Subset & Scans & All & Out of view & Classes \\
\midrule
Development & 243 & 42,150 & 27,568 & 4 \\
Test 1 & 128 & 18,085 & 10,455 & 3 \\
Test 2 & 549 & 96,213 & 62,925 & 4 \\
\bottomrule
\end{tabular}
\end{table}

\subsection{Automatic Labels and Human Judgment}
Automatic labels are produced by segmenting the five-camera panorama with the same segmentation model and class grouping. A cell is labeled when it has at least three distinct LiDAR ground points with valid projections and its highest mean class probability is at least 0.5. The rule was selected on 500 cells from the training interval (set~A) and assessed on 600 cells from the evaluation interval (set~B) before adoption. Human judgment used out-of-view cells at 1 to 20~m with at least three valid ground-point correspondences, drawn regardless of label status. Each cell was shown as its points on the five-camera panorama, without labels or predictions, and assigned a class or marked other or unsure. Other and unsure cells were excluded. On the 393 assessable cells of set~B, the rule labeled 94.1\% and agreed with human judgment on 89.7\% of the labeled cells.

Because the two methods agree on most randomly drawn cells, 150 additional cells where their predictions differ were judged, of which 76 were assessable. The target population follows the same criteria as the judged cells: the 116,476 out-of-view cells at 1 to 20~m with at least three correspondences in the three subsets, labeled or not. The methods disagree on $d=32.9\%$ of these cells. For method $m$, the population-weighted accuracy on assessable cells is
\begin{equation}
\hat A_m=\sum_s w_s\bigl[(1-d_s)\,\hat a_{\mathrm{same},s}+d_s\,\hat a_{m,\mathrm{diff},s}\bigr],
\label{eq:human}
\end{equation}
where $w_s$ is the share of subset $s$ in the population, $d_s$ its disagreement share, $\hat a_{\mathrm{same},s}$ the accuracy on set~B cells where the methods agree, and $\hat a_{m,\mathrm{diff},s}$ the accuracy on the 188 assessable cells where they differ, 112 from set~B and the 76 additional cells (Supplementary Section~S2).

\subsection{Baselines and Controls}
The matched baseline, denoted LiDAR+BEV+front, is $h'_{\psi'}(\boldsymbol\Phi_g)$. It classifies terrain directly from the same front image and LiDAR scan without generating a panorama and uses all features of the proposed method except the generated ones. It corresponds to PointPainting with one camera on top of a distilled BEV representation and shares the learner, labels, cells, caps, and selection with the proposed method. LiDAR+BEV omits the front-view semantics. Without generation, the sensor-encoder method replaces the generated features with the encoder features $\mathbf F_L+\mathbf F_{\mathrm{ref}}$ and auxiliary class probabilities at the same points (Supplementary Section~S3-F). A LiDAR segmentation network in the style of PointPillars and PolarNet~\cite{lang2019pointpillars,zhang2020polarnet} is trained on the same labels and averaged to 1-m cells (Supplementary Section~S1-C). The generated-segmentation-only method takes the argmax of the terrain components of $\bar{\mathbf s}_g^G$ and falls back to LiDAR+BEV where no point is read. Two test-time controls replace the six generated features of the trained proposed classifier with those of a scene at least 30~s away (shuffled) or with those of the five-camera panorama (an oracle reference that is unavailable at run time). The 8-step variant applies the classifier trained with 20-step panoramas.

\subsection{Metrics and Statistics}
The primary metric is macro-F1 over the terrain classes present in out-of-view cells. Test~1 contains no dirt, so its value averages three classes. Differences are computed from the rounded values in the tables. The 95\% confidence intervals (CIs) are computed on unrounded values from a paired bootstrap over 10-s blocks with 2,000 resamples~\cite{kunsch1989block}, with the same draws for both methods. Human-judgment CIs use a stratified scan bootstrap (Supplementary Section~S2). The CIs are pointwise without multiple-comparison correction, and a difference is called significant when its CI excludes zero.

\section{Experimental Results}
\label{sec:results}
\subsection{Comparison With Baselines}
Table~\ref{tab:main} reports out-of-view macro-F1, with the best run-time method in bold. The proposed method improved macro-F1 over the matched baseline by 6.5 [4.5, 8.6] points on the development subset, 4.2 [1.7, 9.9] points on Test~1, and 5.4 [3.1, 7.6] points on Test~2, and accuracy against automatic labels rose from 57.8\% to 66.5\% on the development subset and from 58.1\% to 66.1\% on Test~2. It exceeded the sensor-encoder method by 7.9 [5.6, 10.3], 9.7 [4.0, 17.0], and 6.8 [4.8, 8.9] points. Extracting and pooling the sensor-encoder features took 56.4~ms per scan.

\begin{table}[!t]
\centering
\caption{Out-of-View Terrain Classification Results (Macro-F1, \%)}
\label{tab:main}
\setlength{\tabcolsep}{4pt}
\begin{tabular}{@{}lccc@{}}
\toprule
Method & Development & Test 1 & Test 2 \\
\midrule
LiDAR+BEV & 44.0 & 74.2 & 44.1 \\
LiDAR+BEV+front (baseline) & 43.9 & 73.8 & 44.2 \\
LiDAR segmentation network & 38.1 & \textbf{80.3} & 37.1 \\
Generated segmentation only & 46.3 & 75.0 & 45.6 \\
Sensor-encoder features & 42.5 & 68.3 & 42.8 \\
Proposed, 20 steps & \textbf{50.4} & 78.0 & \textbf{49.6} \\
Proposed, 8 steps & 49.5 & 78.9 & 49.0 \\
\midrule
Shuffled generated features & 38.3 & 40.1 & 39.0 \\
Five-camera panorama (oracle) & 57.9 & 79.8 & 57.5 \\
\bottomrule
\end{tabular}
\end{table}

\begin{table}[!t]
\centering
\caption{Out-of-View F1 by Terrain Class (\%)}
\label{tab:class}
\setlength{\tabcolsep}{3pt}
\begin{tabular}{@{}lccc@{}}
\toprule
 & \multicolumn{3}{c}{Baseline $\rightarrow$ proposed} \\
\cmidrule(l){2-4}
Class & Development & Test 1 & Test 2 \\
\midrule
Sidewalk & 57.4\,$\rightarrow$\,67.7 & 68.5\,$\rightarrow$\,76.5 & 57.8\,$\rightarrow$\,67.7 \\
Road & 51.1\,$\rightarrow$\,64.1 & 75.2\,$\rightarrow$\,82.2 & 51.4\,$\rightarrow$\,63.6 \\
Grass & 67.3\,$\rightarrow$\,68.6 & 77.7\,$\rightarrow$\,75.3 & 67.6\,$\rightarrow$\,67.0 \\
Dirt & \phantom{0}0.0\,$\rightarrow$\,\phantom{0}1.3 & -- & \phantom{0}0.0\,$\rightarrow$\,\phantom{0}0.0 \\
\bottomrule
\end{tabular}
\end{table}

Table~\ref{tab:class} lists F1 for each terrain class. The gains were largest for sidewalk and road, the two flat classes that differ mainly in color and texture. On Test~2, their F1 rose by 9.9 and 12.2 points. Grass did not improve. On Test~2, its recall fell from 78.8\% to 61.7\% as more grass cells were predicted as sidewalk or road (Supplementary Section~S3-E). Dirt covered only 41 and 117 out-of-view cells of the development subset and Test~2.

\subsection{Qualitative Results}
\begin{figure*}[!t]
\centering
\setlength{\tabcolsep}{1pt}
\begin{tabular}{@{}r@{\hspace{3pt}}cc@{}}
& {\footnotesize Scene 1} & {\footnotesize Scene 2} \\
\footnotesize \begin{tabular}[c]{@{}r@{}}Five-camera\\panorama\end{tabular} & \includegraphics[width=3.1in,trim=0 0 0 64,clip,valign=c]{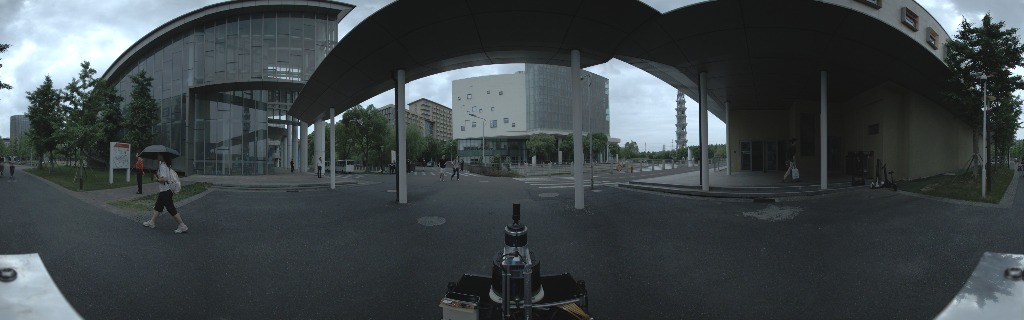} & \includegraphics[width=3.1in,trim=0 0 0 64,clip,valign=c]{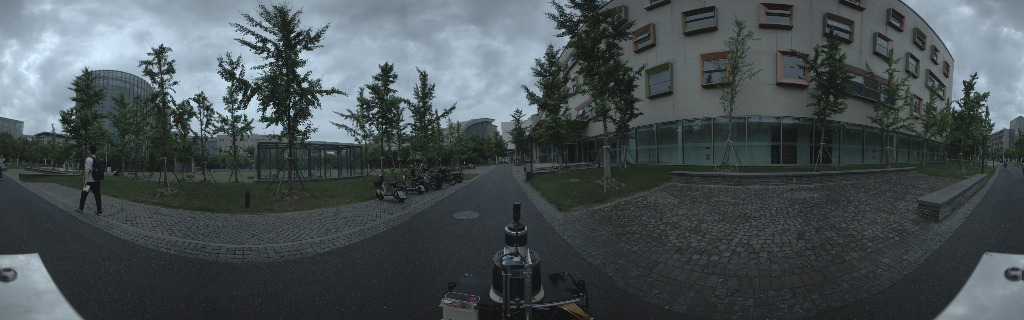} \\[-0.4mm]
\footnotesize \begin{tabular}[c]{@{}r@{}}Five-camera\\segmentation\end{tabular} & \includegraphics[width=3.1in,trim=0 0 0 64,clip,valign=c]{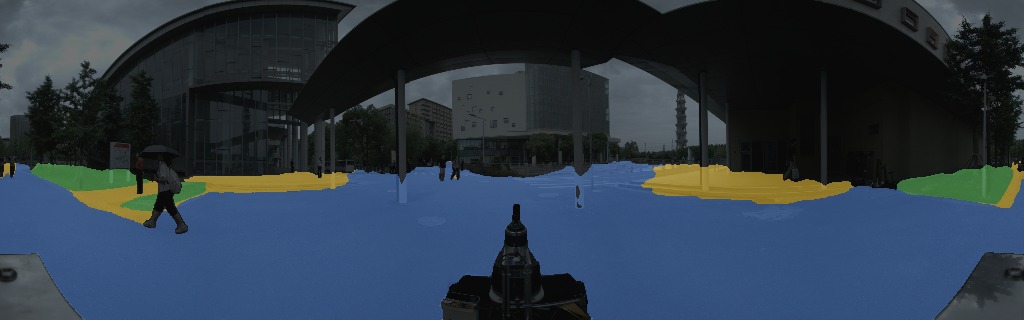} & \includegraphics[width=3.1in,trim=0 0 0 64,clip,valign=c]{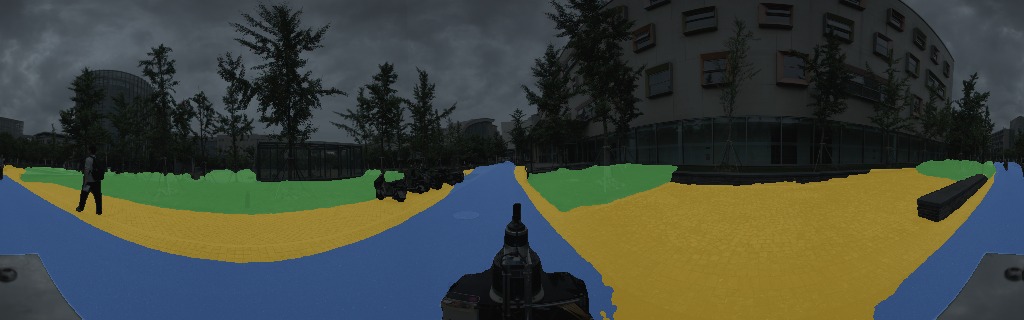} \\[-0.4mm]
\footnotesize \begin{tabular}[c]{@{}r@{}}Generated\\panorama\end{tabular} & \includegraphics[width=3.1in,trim=0 0 0 64,clip,valign=c]{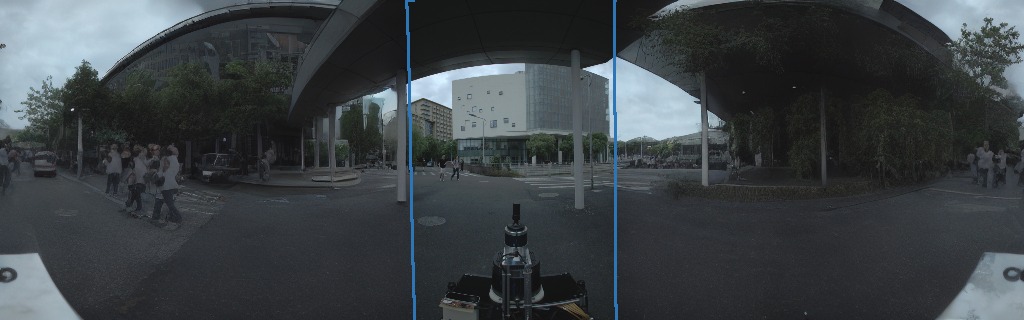} & \includegraphics[width=3.1in,trim=0 0 0 64,clip,valign=c]{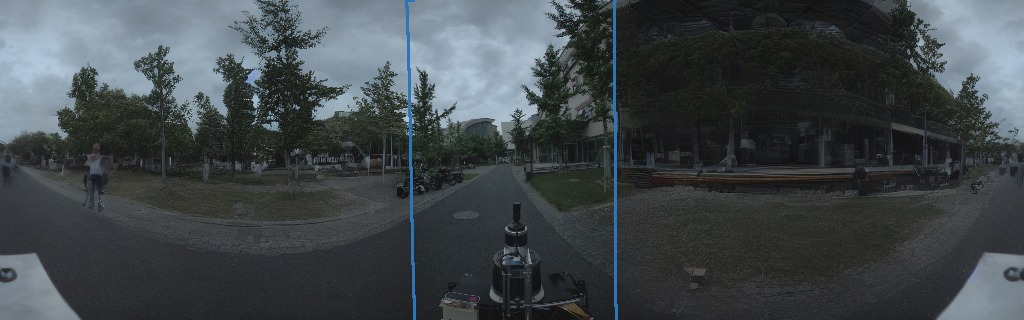} \\[-0.4mm]
\footnotesize \begin{tabular}[c]{@{}r@{}}Generated\\segmentation\end{tabular} & \includegraphics[width=3.1in,trim=0 0 0 64,clip,valign=c]{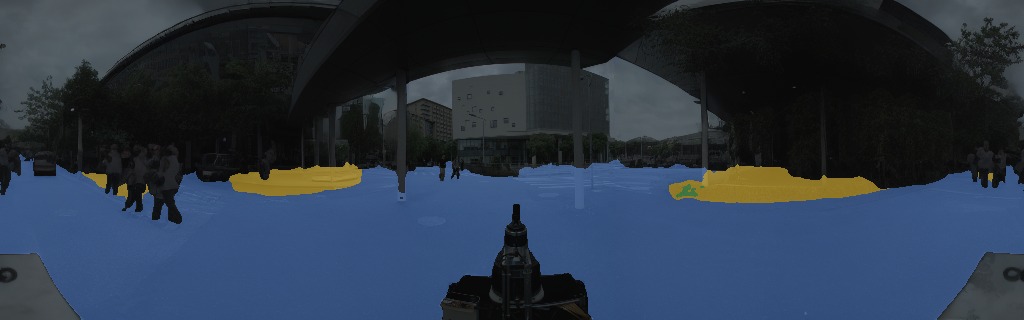} & \includegraphics[width=3.1in,trim=0 0 0 64,clip,valign=c]{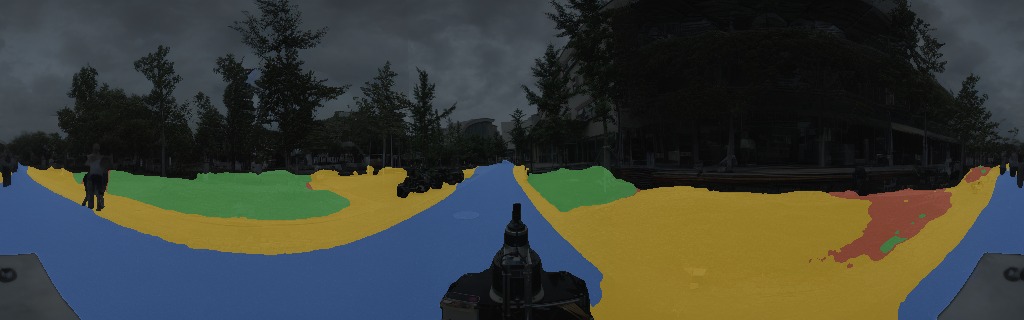} \\[-0.4mm]
\end{tabular}\\[1mm]
\includegraphics{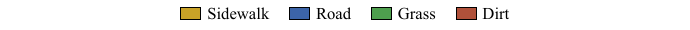}
\caption{Panoramas of the two development scenes of Fig.~\ref{fig:maps} (lower 80\% shown). Rows: the five-camera panorama and its segmentation, which gives the automatic labels, and the generated panorama, with the measured front image between the blue lines, and its segmentation. Terrain classes are colored, and other classes are darkened.}
\label{fig:panoramas}
\end{figure*}

\begin{figure}[!t]
\centering
\includegraphics{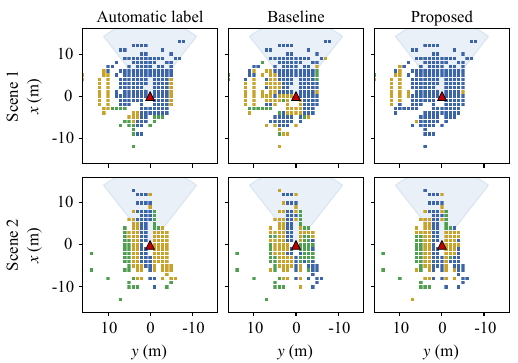}\\[1mm]
\includegraphics[trim=80 0 80 0,clip]{figures/terrain-legend.pdf}
\caption{Terrain maps of the two development scenes of Fig.~\ref{fig:panoramas} from the automatic labels, the baseline, and the proposed method, drawn as in Fig.~\ref{fig:pooling}(c). Cells with front correspondences are excluded from the scores.}
\label{fig:maps}
\end{figure}

Fig.~\ref{fig:panoramas} shows generated panoramas and their segmentations for two development scenes. Outside the front-camera view, the generated panoramas reproduce the arrangement of sidewalk, road, and grass in the five-camera panoramas, but not their exact boundaries. Fig.~\ref{fig:maps} shows terrain maps of the same two scenes. Scene~1 is also the scene of Fig.~\ref{fig:pooling}. In the first, the baseline labeled most of the road to the left of and behind the robot as sidewalk. In the second, it labeled the sidewalk to the right as road and grass. In both scenes, the proposed maps were closer to the automatic labels, in particular for the flat sidewalk and road surfaces that LiDAR geometry alone does not separate.

\subsection{Ablation Study}
Table~\ref{tab:ablation} separates the two parts of the generated features. Adding the generated class probabilities without the correspondence count gave gains of 6.6 and 5.4 points on the development subset and Test~2, whereas the count alone changed macro-F1 by 0.1 and $-0.1$ points (Supplementary Section~S3-A). Replacing the generated features of the trained classifier with those of another scene reduced macro-F1 below that of the baseline on every subset (Table~\ref{tab:main}), indicating that the improvement requires scene-consistent generated content.

\begin{table}[!t]
\centering
\caption{Generated Feature Block Ablation (Macro-F1, \%)}
\label{tab:ablation}
\setlength{\tabcolsep}{3.5pt}
\begin{tabular}{@{}lcccc@{}}
\toprule
Inputs & Features & Development & Test 1 & Test 2 \\
\midrule
Baseline & 48 & 43.9 & 73.8 & 44.2 \\
+ correspondence count & 49 & 44.0 & 73.7 & 44.1 \\
+ class probabilities & 53 & 50.5 & 78.1 & 49.6 \\
+ both (proposed) & 54 & 50.4 & 78.0 & 49.6 \\
\bottomrule
\end{tabular}
\end{table}

\subsection{Robustness}
Because the three subsets are interleaved frames of one route, the route was also cut into three sub-trajectories separated by 30-m buffers, so that no evaluated cell lies within 1~m of a cell of another sub-trajectory. The gain was 5.0 [2.6, 7.6] over all retained scans, with positive point estimates on all three sub-trajectories (Table~\ref{tab:spatial} and Supplementary Section~S3-B). The evaluation route ends at the start of the training route. Without the out-of-view cells in 1-m cells labeled in training (10.3\%, 33.2\%, and 9.7\% on the development subset, Test~1, and Test~2), the gains were 7.5 [5.4, 9.8], 6.9 [1.4, 10.1], and 6.4 [4.1, 8.8] (Supplementary Section~S3-C). Table~\ref{tab:robust} repeats the comparison (baseline $\rightarrow$ proposed) under changed inputs, each with its own matched baseline. The last three settings use a subsampled training set of 3,059 scans. Adding the mean features of the eight neighboring cells to every method strengthened the baseline, and the improvement remained significant on all three subsets. Panoramas from the off-the-shelf inpainting model without LiDAR conditioning or fine-tuning stayed close to the baseline. Replacing Mask2Former with SAM~3~\cite{carion2025sam3} and refitting both classifiers retained significant improvements on the development subset and Test~2 (Supplementary Section~S3-D). Over five generation seeds with a fixed classifier, development macro-F1 was 50.2 (standard deviation 0.6), and every seed yielded a significant improvement on the development subset and Test~2.

\begin{table}[!t]
\centering
\caption{Spatially Separated Evaluation (Macro-F1, \%)}
\label{tab:spatial}
\setlength{\tabcolsep}{3.5pt}
\begin{tabular}{@{}lccc@{}}
\toprule
Scans & Baseline & Proposed & Difference [95\% CI] \\
\midrule
All retained (708) & 46.7 & 51.7 & 5.0 [2.6, 7.6] \\
Sub-trajectory 1 (281) & 37.9 & 39.5 & 1.6 [$-$0.6, 3.9] \\
Sub-trajectory 2 (196) & 38.8 & 47.2 & 8.4 [6.1, 10.9] \\
Sub-trajectory 3 (231) & 49.3 & 54.0 & 4.7 [0.9, 10.5] \\
\bottomrule
\end{tabular}
\end{table}

\begin{table}[!t]
\centering
\caption{Out-of-View Macro-F1 Under Changed Inputs (\%)}
\label{tab:robust}
\setlength{\tabcolsep}{3pt}
\begin{tabular}{@{}lccc@{}}
\toprule
 & \multicolumn{3}{c}{Baseline $\rightarrow$ proposed} \\
\cmidrule(l){2-4}
Setting & Development & Test 1 & Test 2 \\
\midrule
Neighbor-cell features & 46.7\,$\rightarrow$\,51.3 & 75.9\,$\rightarrow$\,78.5 & 46.9\,$\rightarrow$\,50.1 \\
Subsampled training set & 44.2\,$\rightarrow$\,49.8 & 73.6\,$\rightarrow$\,78.1 & 44.4\,$\rightarrow$\,49.3 \\
Off-the-shelf inpainting & 44.2\,$\rightarrow$\,44.8 & 73.6\,$\rightarrow$\,72.7 & 44.4\,$\rightarrow$\,44.9 \\
SAM 3 segmentation & 44.2\,$\rightarrow$\,48.5 & 73.6\,$\rightarrow$\,77.6 & 44.2\,$\rightarrow$\,48.1 \\
\bottomrule
\end{tabular}
\end{table}

\subsection{Human-Judgment Validation}
Because the automatic labels, the readout, and the generator's semantic-agreement loss use the same segmentation model, the human judgments provide evidence independent of that model. On the 76 additional assessable cells where the two methods disagreed, human judgment agreed with the proposed method on 61.8\% and with the baseline on 25.0\% (difference 36.8 [18.4, 54.7] percentage points). With (\ref{eq:human}), which weights the accuracies on assessable judged cells by the population shares, the estimated accuracy for out-of-view cells at 1 to 20~m was 67.3\% for the baseline and 76.2\% for the 20-step proposed method, a difference of 8.9 [4.3, 13.6] percentage points (Supplementary Section~S2).

\subsection{Latency}
Table~\ref{tab:cost} gives the mean latencies of point-cloud preprocessing (Prep.), BEV extraction, panorama generation (Gen.), segmentation (Seg.), and cell features, pooling, and the classifier (Cls.) over 40 Test~2 scans on the devices listed: an Intel Core i7-13700 central processing unit (CPU) and RTX 3070 and RTX 4090 graphics processing units (GPUs). Total sums the stages, and E2E is the end-to-end latency measured separately (Supplementary Section~S1-D). Generation dominates.

\begin{table}[!t]
\centering
\caption{Mean Latency per Scan by Processing Stage}
\label{tab:cost}
\setlength{\tabcolsep}{3.4pt}
\begin{tabular}{@{}lccccccc@{}}
\toprule
 & \multicolumn{7}{c}{Latency (ms)} \\
\cmidrule(l){2-8}
Method & Prep. & BEV & Gen. & Seg. & Cls. & Total & E2E \\
Device & CPU & 3070 & 4090 & 4090 & CPU & & \\
\midrule
Baseline & 140 & 60 & -- & \phantom{0}50 & 60 & \phantom{1,}310 & \phantom{1,}356 \\
Proposed, 8 steps & 140 & 60 & \phantom{1,}760 & 210 & 60 & 1,230 & 1,250 \\
Proposed, 20 steps & 140 & 60 & 1,640 & 230 & 60 & 2,130 & 1,988 \\
\bottomrule
\end{tabular}
\end{table}

\section{Discussion and Limitations}
\label{sec:discussion}
\label{sec:limitations}
A generated image, although not an observation, supplied useful terrain evidence in a design that segments it at image resolution and reads it only at LiDAR-measured locations. The approach adds no camera at run time and uses off-the-shelf segmentation models such as SAM~3 without fine-tuning them.

The evaluation used automatic labels on one traversal whose evaluation route partly revisits the training route, and dirt was too rare to be evaluated reliably. Of 40 additional cells automatically labeled dirt, all 26 assessable ones were judged sidewalk~\cite{jang2026thesis}. The gain on the first spatially separated sub-trajectory was not significant. At 10--20~m, the accuracy gain was significant only on Test~1 (Supplementary Section~S3-E). On Test~1 itself, the LiDAR segmentation network scored higher, and the SAM~3 gain was not significant (4.0 [$-2.9$, 8.6]). Generated appearance can also differ from the scene, as when a lawn beside the robot was generated as paving (Supplementary Fig.~S3). We did not compare against accumulating past front-camera views or test sensitivity to calibration and timing errors. At 1,230~ms per scan, a robot moving at 2.0~m/s travels about 2.5~m.

\section{Conclusion}
\label{sec:conclusion}
A generated panorama, sampled only at LiDAR ground points, extended terrain sensing beyond the front-camera view without adding a camera. On one ShanghaiTech traversal, the gains over a matched baseline were clearest for sidewalk and road, whose out-of-view F1 rose by 7.0 to 13.0 points, whereas grass showed no gain. Macro-F1 rose by 4.2 to 6.5 points, and the population-weighted human-judgment estimate of out-of-view accuracy rose from 67.3\% to 76.2\%. Future work will evaluate other sites and seasons, apply the terrain map to real stair-climbing and wheel-legged robots, accumulate consecutive scans, calibrate the class probabilities for speed planning, and reduce latency by distillation.

\section*{Acknowledgment}
During the preparation of this article, the authors used Claude (Anthropic) to improve its language and readability. After using this tool, the authors reviewed and edited the content as needed and take full responsibility for the content of this article.

\bibliographystyle{IEEEtran}
\bibliography{refs}

\begingroup\hyphenpenalty=10000\exhyphenpenalty=10000\emergencystretch=2em
\begin{IEEEbiography}[{\includegraphics[width=1in,height=1.25in,clip,keepaspectratio]{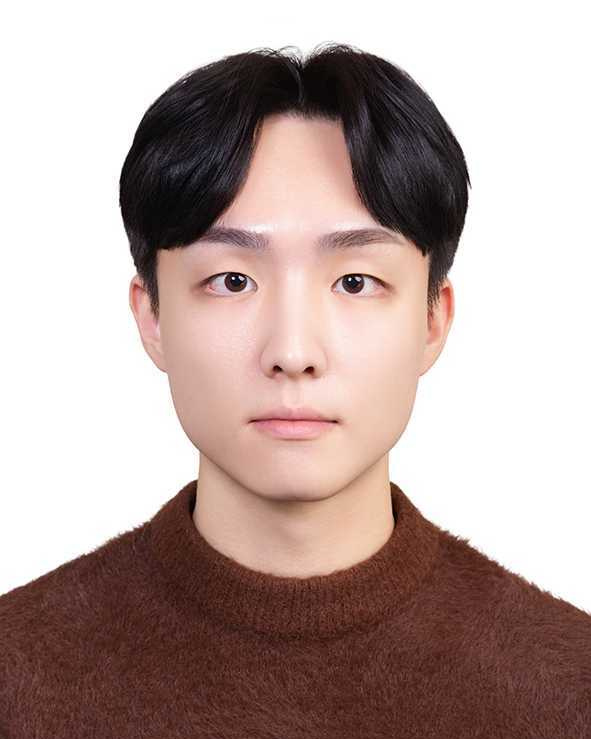}}]{HyunSeo Jang}
received the B.S. degree in mobility science and engineering from Korea University, Sejong, Republic of Korea, in 2025, and is currently pursuing the M.S. degree with the Department of Mobility Science and Engineering, Korea University. Research interests include camera and LiDAR perception, generative models for robot sensing, and terrain-aware locomotion of stair-climbing and wheel-legged robots.
\end{IEEEbiography}

\begin{IEEEbiography}[{\includegraphics[width=1in,height=1.25in,clip,keepaspectratio]{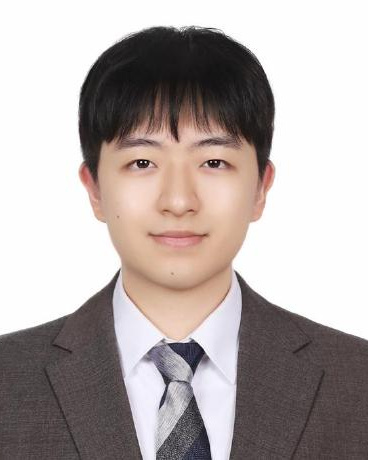}}]{MinHyoung Jeoung}
received the B.S. degree in information and communication engineering from Hannam University, Daejeon, Republic of Korea, in 2025, and is currently pursuing the M.S. degree with the Department of Mobility Science and Engineering, Korea University, Sejong, Republic of Korea. Research interests include autonomous vehicles and mobile robot platforms.
\end{IEEEbiography}

\begin{IEEEbiography}[{\includegraphics[width=1in,height=1.25in,clip,keepaspectratio]{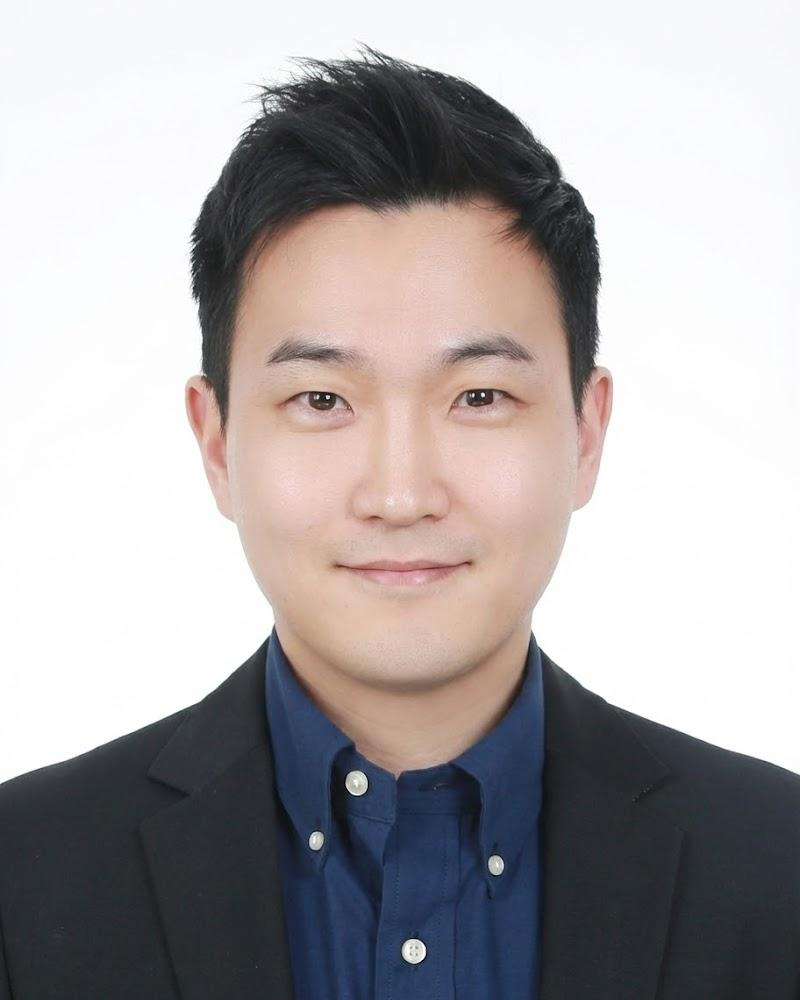}}]{YoungEun Song}
received the Ph.D. degree in electrical engineering and information systems from The University of Tokyo, Tokyo, Japan, in 2013, and is currently an Associate Professor with the Department of Mobility Science and Engineering, Korea University, Sejong, Republic of Korea, and the CEO of FieldRo. Research interests include logistics automation, autonomous driving, and mobile robot platforms.
\end{IEEEbiography}
\endgroup
\vspace*{\fill}
\end{document}